\documentclass[letterpaper]{article} 
\usepackage{aaai2027}  
\usepackage[hyphens]{url}  
\usepackage{graphicx} 
\usepackage{natbib}  
\usepackage{caption} 
\usepackage{booktabs}
\usepackage{amsmath}
\usepackage{amssymb}
\newcommand{\odyn}{o_{\mathrm{dyn}}}
\newcommand{\oenv}{o_{\mathrm{env}}}
\newcommand{\Rphi}{R_{\phi^\ast}}
\newcommand{\Fnd}{F_{n,d}}

\title{Online Impedance Adaptation for Contact-Rich Manipulation\\via Differentiable Reward Gradients}
\author{
    Ziqi Wang\textsuperscript{\rm 1},
    Bruce Qing Tang\textsuperscript{\rm 2}\corresponding,
    Lingbo Feng\textsuperscript{\rm 2},
    Chang Liu\textsuperscript{\rm 3},
    Zhibo Pang\textsuperscript{\rm 3}\corresponding
}
\affiliations{
    \textsuperscript{\rm 1}School of Mechanics and Engineering Science, Peking University, Beijing 100871, China\\
    \textsuperscript{\rm 2}ENNEW Technology, ENN Group, Langfang, Hebei 065001, China\\
    \textsuperscript{\rm 3}School of Advanced Manufacturing and Robotics, Peking University, Beijing 100871, China\\
    wangziqi94@stu.pku.edu.cn, tangqing@enn.cn, fenglingbo@enn.cn, changliucoe@pku.edu.cn, zhibo.pang@pku.edu.cn
}

\copyrighttext{Accepted by AAAI 2027.}

\begin{document}

\maketitle

\begin{abstract}
Contact-rich manipulation with highly compliant tools---wiping a surface with a sponge---resists classical variable impedance control, because the tool's nonlinear, hysteretic dynamics defy precise modeling, while reinforcement learning needs orders of magnitude more physical trials to tune the gains. We adapt impedance online from a budget of 400 physical trials. A compact surrogate reward model, trained on these trials and then frozen, maps the measured tactile state and the candidate stiffness and damping gains to a bounded interaction-quality score. At each stroke boundary a trust-region step along the model's analytic gradient updates the gains for the next stroke, so they follow a smooth, bounded trajectory. A warm start---a short physical probe plus a search on the frozen model---handles anticipated context changes, and the online step handles abrupt ones: on a held-out low-friction surface the controller recovers near-optimal compliance within about six strokes. On a high-friction surface far outside the training range, under a matched protocol with the same reward and safety limit, the bounded update keeps the peak normal force about half that of Bayesian optimization and policy learning, which drive the arm past a 50\,N cutoff. All methods optimize the same physical reward; the difference is the update rule. A bounded local gradient step on a frozen reward keeps the commanded gains near the tested region out of distribution, whereas an acquisition function's exploration term and a policy's extrapolation both push the gains to untested extremes once the surface changes---a mechanism we demonstrate on hardware and in a calibrated numerical study. Compared with a trust-region Bayesian optimizer, our surrogate reaches similar quality and safety at a much lower computational cost: a constant-time gradient step of about 0.3\,ms instead of a Gaussian-process refit that grows cubically with data.
\end{abstract}

\section{Introduction}
Contact-rich manipulation---wiping, scraping, assembly---requires stable contact under environmental uncertainty such as time-varying friction and sudden stiffness transitions. Impedance control regulates the compliance between end-effector and environment through a virtual mass--spring--damper \citep{hogan1985}, but tuning the Cartesian stiffness and damping is hard: the parameters are strongly coupled, and gains tuned for one surface fail as soon as texture or moisture shifts. Compliant tools such as sponges make this worse, since their nonlinear deformation and hysteresis violate the linear interaction assumptions behind analytical tuning rules. Model-free reinforcement learning avoids explicit modeling by mapping observations directly to gains, but exploring a continuous parameter space can take tens of thousands of physical trials, accelerating wear and limiting deployment.

We instead treat variable impedance adaptation as online optimization of a learned reward. A compact surrogate reward model is fit once to 400 physical trials and frozen. During deployment an impedance controller executes each stroke with fixed gains; at the stroke boundary the frozen model, re-conditioned on what the stroke measured, supplies an analytic gradient with respect to the four gains, and a trust-region step updates them for the next stroke. Although we study sponge wiping, the formulation assumes only a differentiable reward over a bounded, low-dimensional parameter space and one physical evaluation per update, so it applies to other contact-rich tuning problems where each trial is costly.

Our central finding is empirical. Given the same physically grounded reward, a bounded local step keeps the commanded gains near the tested region when the surface moves out of distribution, whereas the exploration term of an acquisition function and the extrapolation of a learned policy push them to untested extremes that produce high contact forces. A trust-region Bayesian optimizer, TuRBO \citep{eriksson2019turbo}, which optimizes its own Gaussian-process reward, is as safe as our method; we read this as support for the claim that safety comes from bounding the step rather than from our particular model. Our method matches its quality and safety at a much lower computational cost, with a constant-time update and tighter run-to-run consistency. We make four contributions:
\begin{itemize}
\item A stroke-level adaptation scheme that differentiates a frozen reward model inside a trust region, needing 400 offline trials and one physical stroke per update.
\item Hardware evaluation on four surfaces spanning an order of magnitude in friction, two held out from training, including a matched comparison with BO, Offline SAC, TuRBO and SafeOpt.
\item Identification of the bounded local step as the factor that keeps the commanded gains safe, through a comparison of search rules with the same reward and initial gains and a trust-region baseline, together with a physical account based on task-axis stiffness anisotropy.
\item Hardware tests of the update direction itself: physical perturbations, a closed-loop comparison with causal and pre-action gradients, and multi-seed stability.
\end{itemize}

\section{Related Work}
\textbf{Classical and variable impedance control.} Because fixed impedance cannot be both compliant at first contact and accurate in steady state, variable impedance control adjusts the parameters online through analytical models, error-gain laws, or energy-bounding constraints \citep{ikeura1995,love1995}, with recent passivation frameworks for time-varying stiffness \citep{muhlbauer2026}. Highly compliant tools break these assumptions: viscoelastic hysteresis and micro-scale stick--slip make analytical modeling impractical, and rule-based adjustment can trigger chatter under small environmental changes.

\textbf{Learning-based impedance tuning.} Reinforcement learning has been used to map observations to impedance parameters \citep{buchli2011,martin2019,bogdanovic2020}, with variable-impedance skills for contact-rich manipulation \citep{yang2022}, generalization through compliant profiles \citep{zeng2022}, impedance learning in unknown environments \citep{xing2023}, data-efficient variable impedance control \citep{anand2024}, safe polishing via ensemble Q-learning \citep{cramer2025}, diffusion policies for compliance \citep{hou2025}, and stability and passivity guarantees \citep{pan2023}. Online admittance residual learning adapts compliance parameters from force feedback on contact-rich hardware \citep{zhang2023}, and online iterative learning has narrowed the sim-to-real gap in deformable-object manipulation \citep{chen2025}. These methods update a policy or value function from interaction, and sample efficiency on hardware remains the bottleneck. We fit a compact reward model offline and keep it frozen; adaptation is a bounded gradient step on that model, with no policy or value network.

\textbf{Offline model-based optimization and safe search.} Fitting a model of an objective from a fixed dataset and optimizing inputs against it connects our approach to offline model-based optimization, including COMs, RoMA, MINs and CbAS \citep{trabucco2021,yu2021roma,kumar2020mins,brookes2019}, which counter surrogate exploitation outside the data distribution with conservative or locally smooth objectives, and to differentiable controller tuning such as DiffTune \citep{cheng2024difftune}. Trust-region and safe Bayesian optimization keep queries local \citep{eriksson2019turbo} or inside a high-probability safe set \citep{sui2015safeopt,berkenkamp2016}. Our contribution is not another optimizer in these families but a stroke-level deployment of a frozen surrogate on contact-rich hardware and a characterization of which design element keeps contact forces safe out of distribution.

\begin{figure*}[t]
\centering
\includegraphics[width=0.94\textwidth]{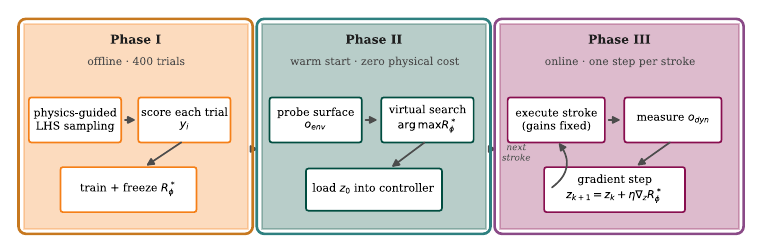}
\caption{From offline data to online adaptation. Phase I trains and freezes the reward model on 400 physical trials. Phase II runs a short physical probe to estimate the surface and searches the frozen model for an initial gain set, with no optimization rollouts. Phase III executes each stroke with fixed gains, measures the stroke, and takes one bounded gradient step on the frozen model before the next stroke.}
\label{fig:phases}
\end{figure*}

\section{Method}
The method runs in three phases---offline training, a warm start, and per-stroke online adaptation (Figure~\ref{fig:phases}).

\textbf{Problem formulation.} The observation at stroke $k$ is $o_k=\{\oenv,\odyn,\Fnd\}$. The environmental context $\oenv=\{\mu_{\mathrm{env}},k_{\mathrm{env}}\}$ holds the surface friction coefficient and structural stiffness. The tactile state
$\odyn=[F_n,F_t,v_n,v_t,\Delta x_n,\Delta x_t]^\top\in\mathbb{R}^6$
holds the stroke-averaged normal and tangential contact forces, the corresponding velocities, and the normal and tangential deviations from the commanded path; all are available from the force--torque sensor and the controller state at the stroke boundary. The target normal force $\Fnd$ is fixed by task logic as a contextual condition, since treating it as free yields trivial non-contact solutions \citep{buchli2011,martin2019}. The control vector is $z_k=\{K_{n,k},K_{t,k},D_{n,k},D_{t,k}\}$. On each translational axis an admittance controller renders $M\ddot{x}+D\dot{x}+K(x-x_{\mathrm{ref}})=F_e$, where on the contact normal the force error relative to $\Fnd$ drives commanded motion. The virtual mass is fixed at $M=\mathrm{diag}(5,5,10)$\,kg for all methods; only the four gains change, and only at stroke boundaries, so impedance is piecewise constant and the high-rate loop sees no gain transients. The stroke-level problem is $\max_{z_k}\Rphi(\oenv,\odyn,z_k\mid\Fnd)$.

\textbf{Physical scoring.} Each trial is labeled by a bounded score $y=(g_{f}+g_{v}+g_{\sigma}+g_{ss})\cdot g_{\mathrm{pos}}\in[0,4]$. The four terms are Gaussian kernels $g_i=\exp(-(\Delta f_i/\sigma_i)^2)$ of the relative force-tracking error, the RMS normal-velocity oscillation, the normal-force variance, and a stick--slip index (the share of tangential-force spectral energy above 10\,Hz). Each scale $\sigma_i$ equals the standard deviation of its raw quantity over the offline data ($0.187$, $0.0163$\,m/s, $105$\,N$^2$, $0.03$), so a one-standard-deviation deviation in any metric costs about the same score. The gate $g_{\mathrm{pos}}=1/(1+(\Delta x_t/70\,\mathrm{mm})^8)$ collapses the score if the tool stalls, which removes the degenerate ``stop moving'' solution. The dataset is $\mathcal{D}=\{(o_i,z_i,y_i)\}_{i=1}^{400}$.

\textbf{Offline sampling.} The 400 gain settings are drawn by Latin hypercube sampling over the hardware box, pruned by two physical observations. The sponge and the arm act as springs in series, $K_{\mathrm{sys}}=K_nK_s/(K_n+K_s)$ with $K_s\approx800$\,N/m, so the sensitivity $dK_{\mathrm{sys}}/dK_n=(K_s/(K_n+K_s))^2$ falls from about 0.93 at $K_n=30$ to 0.30 at $K_n=650$: the upper stiffness range carries less distinguishable information per trial and is sampled more sparsely. Low damping combined with high stiffness places the contact near a lightly damped resonance where a stroke chatters, so those corners are removed before sampling. The design stays space-filling while spending no trials on redundant or unsafe settings.

\textbf{Surrogate reward model.} The surrogate is deliberately compact: the 13-dimensional input (environment, tactile state, target force, gains) feeds two tanh layers of 16 units and a sigmoid output scaled to $[0,4]$ (13--16--16--1, about 500 parameters), small enough to fit from a few hundred trials and to differentiate in a fraction of a millisecond. It is trained by mean squared error with Adam and $L_2$ weight decay ($10^{-3}$). Weight decay keeps the layer spectral norms near one (1.19, 1.34 and 1.11 for the deployed model), which moderates the surrogate's Lipschitz constant and hence how much consecutive gradients can differ; we do not enforce a certified spectral-norm bound, and no such bound would extend to the physical force map, which can switch modes at contact and stick--slip transitions.

\textbf{Bounded online update.} After stroke $k$ the measured $\odyn{,}_k$ and a refreshed friction estimate are written into the model's input, and the frozen surrogate is maximized over the gains by gradient ascent confined to a box (trust region) around the current gains,
\begin{gather*}
z_{k+1}=\Pi_{[z_{\min},z_{\max}]}\big(\hat z_{k+1}\big),\quad
\hat z_{k+1}=\operatorname*{arg\,max}_{z\in\mathcal{T}_k}\Rphi(o_k,z),\\
\mathcal{T}_k=\{z:\ |z_i-z_{k,i}|\le\rho\,(z_i^{\max}-z_i^{\min}),\ i=1,\dots,4\},
\end{gather*}
where $o_k$ holds $\oenv$, $\odyn{,}_k$ and $\Fnd$, $\rho=0.15$, and the ascent steps $z\leftarrow z+\eta\,\nabla_z\Rphi$ clipped back into $\mathcal{T}_k$. The trust region is a per-coordinate ($L_\infty$) box in normalized gain space and the local model is the frozen surrogate itself, not a quadratic approximation; $\Pi$ projects onto the hardware bounds $D_n\in[100,1400]$, $K_n\in[30,650]$, $D_t\in[30,650]$, $K_t\in[50,1200]$ (N\,s/m and N/m). How often the box binds depends on the regime. In the warm-started high-friction runs it never binds (largest normalized step 0.045, mean 0.038), so locality comes from the gradient itself: near a good operating point the reward penalizes force and path error and its gradient is small. In cold-start recovery on metal it binds on about 49\% of steps, almost all in the first two strokes. The box caps how fast the commanded gains, and hence the contact force, can change between strokes; it is a bound on step size, not a guarantee of staying within the data support.

\textbf{What the gradient is.} The step uses $\nabla_z\Rphi$ at the just-measured $\odyn{,}_k$, holding that observation fixed. Because $\odyn{,}_k$ was produced by the previous gains, this partial derivative omits the term $(\partial R/\partial\odyn)(\partial\odyn/\partial z)$ that a full causal derivative of next-stroke reward would include, so it is not an unbiased estimate of the control gradient. We treat its usefulness as an empirical property and test it directly on hardware (see Validating the Update Direction), where it improves the measured next-stroke reward at least as well as a causal variant.

\textbf{Warm start.} On a new surface a low-risk probe along the $Z$ and $X$ axes estimates $\oenv$. With $\oenv$ fixed and the tactile input set to a nominal profile, the reward reduces to a function of the four gains, and a grid search over the frozen model gives the initial gains $z_0=\arg\max_{z}\Rphi(\oenv,o_{\mathrm{dyn,nom}},z)$, at no physical cost beyond the probe. The warm start handles anticipated context changes; the online step handles abrupt ones.

\textbf{Interaction accounting.} Every method receives the same 400 offline trials (about 26\,s each, under three hours of robot time) and one physical evaluation per stroke; the probe is a short contact, not an optimization rollout, and the online update itself needs no extra physical trials.

\section{Experiments}
\begin{figure}[tb]
\centering
\includegraphics[width=\columnwidth]{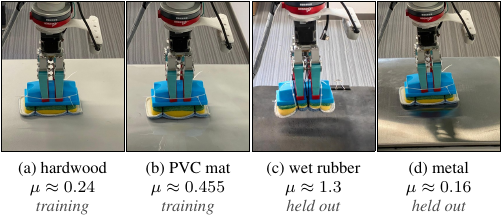}
\caption{The four substrates, spanning an order of magnitude in friction. The same arm, sensor and sponge tool are used throughout; only the surface changes.}
\label{fig:setup}
\end{figure}

\textbf{Setup.} All hardware experiments use a 7-DoF arm (Realman RM75) with a wrist-mounted six-axis force--torque sensor and a sponge tool (Figure~\ref{fig:setup}). One stroke is a zig-zag sweep of six straight 0.22\,m contact stripes over a $0.22\times0.10$\,m region, lasting $26.0\pm2.7$\,s; forces are recorded at 250\,Hz and aggregated at the stroke boundary. The 400 offline trials were collected on a hardwood table ($\mu\approx0.24$) and a PVC mat ($\mu\approx0.455$). Two surfaces are held out on opposite sides of this range: a polished metal plate ($\mu\approx0.16$) and a rubber mat wetted to $\mu\approx1.3$, which tilts the sponge and induces stick--slip. The target force is 5\,N on rubber and 10\,N on metal and PVC. The hardware watchdog is a 50\,N normal-force cutoff, the measured level at which the sponge fixture bends near failure.

\subsection{Numerical Study}
Physical trials are too costly for a statistically powered comparison against sequential optimizers, so we build a testbed from the same 400 trials: an ensemble observation model maps $(\oenv,z)$ to the measured quantities of a stroke, which the exact scoring code then scores. Its residual spread sets the noise every optimizer faces. We compare six baselines under the same bounds, the same 400-trial budget and one evaluation per stroke. Offline SAC \citep{haarnoja2018} is trained on the 400 trials, with the observation available before each stroke as its state; Online SAC instead collects its own 400 interactions. BO-400 fits a contextual Gaussian process (Mat\'ern-5/2, ARD) to the 400 trials and keeps refining it online with expected improvement (EI) \citep{snoek2012}; BO-30 follows the native sequential protocol from 30 initial trials \citep{berkenkamp2016}. GP-mean-gradient ascends the GP posterior mean, which is BO with exploration removed, and CMA-ES \citep{hansen2001} replaces the acquisition step with an evolution strategy.

\begin{figure}[tb]
\centering
\includegraphics[width=\columnwidth]{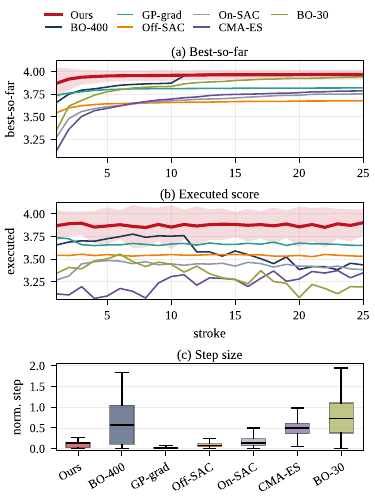}
\caption{Numerical study on a testbed fitted to the 400 trials (50 seeds, three contexts; shading $\pm1$ SD over the 150 runs). (a) Best-so-far score; the warm start opens near the plateau. (b) Score of the gains actually executed at each stroke (horizontal axis: stroke), which is what the workpiece experiences. (c) Normalized per-stroke steps. Seeds share one fitted testbed, so the study ranks methods under matched conditions rather than certifying absolute quality.}
\label{fig:numerical}
\end{figure}

Over 50 seeds on the three well-conditioned contexts, our method opens at a first-stroke score of 3.88, above every baseline (BO-400 3.54, GP-mean-gradient 3.74, Offline SAC 3.54, Online SAC 3.04, CMA-ES 2.74, BO-30 3.48), because the warm start is a global search on the frozen model (Figure~\ref{fig:numerical}a). It reaches 90\% of its optimum in about 3 strokes versus 9 for the Bayesian baselines, and its executed score over the last five strokes, $3.88\pm0.18$, is the highest and least variable (Wilcoxon $p<0.001$). The best-so-far score of BO-400 catches up by stroke 12, yet at that stroke BO-400 executes parameters scoring 3.58 against our 3.87 (Figure~\ref{fig:numerical}b): EI keeps querying informative regions after finding a good point. The gap between best-so-far and executed score at convergence is 0.09 for us against 0.56 for BO-400 and 0.76 for BO-30. Our per-stroke steps stay small (median 0.13 of the normalized box, at most 0.27), while the query-driven baselines take heavy-tailed steps (BO-400 median 0.58, up to 1.83; Figure~\ref{fig:numerical}c). We exclude one context ($\mu=0.24$ at low force) where stick--slip is essentially unpredictable and every method degrades; the testbed is fitted inside the training support, so it ranks methods but cannot certify out-of-distribution behavior.

\textbf{Step size under a common reward.} To separate what drives safety---the reward content, the bounded step, or exploration---we run several search rules on the testbed with the same reward and the same start, and measure how far each rule steps through the normalized gain box per stroke. Standard EI jumps a large fraction of the box in one stroke (worst step 0.96). All bounded rules stay local (worst step 0.12--0.15): our trust-region step, an unclipped gradient step, EI restricted to the trust region, and random search within it. Adding a trust region to EI removes its jumps. Under a common reward, the bounded local step is what keeps the search among the tested gains. GP-mean-gradient behaves the same way: it takes among the smallest steps but converges below BO-400, so the bounded step governs whether a search reaches extreme gains, while the reward model governs which tested point it settles on.

\begin{figure}[tb]
\centering
\includegraphics[width=\columnwidth]{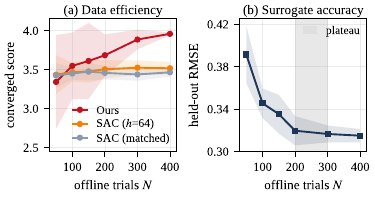}
\caption{Data budget (30 seeds). (a) Converged score versus offline trials $N$ for our reward model, Offline SAC ($h{=}64$), and SAC shrunk to our parameter count. (b) Held-out RMSE of our surrogate, which plateaus by $N\approx200$--$300$ (shaded).}
\label{fig:budget}
\end{figure}

\textbf{Data efficiency of the reward model.} Our reward model is also more data-efficient than a policy: at $N=50$ Offline SAC is slightly ahead (3.43 vs 3.34), but at $N=400$ ours reaches 3.96 ($\pm0.02$) while SAC stays near 3.5; shrinking SAC's actor--critic ($\sim$15k parameters) to our model's size leaves it at 3.46. Retraining our model on nested subsets (30 seeds) shows that held-out RMSE and downstream score plateau together by $N\approx200$--$300$ (Figure~\ref{fig:budget}), so the 400-trial budget sits at diminishing returns with margin rather than being tuned to the task. The gap to SAC therefore comes from the problem factorization---regressing a score for a given setting versus learning the full observation-to-gain map---not from network capacity.

\subsection{Recovery from Distribution Shift}
\begin{figure}[tb]
\centering
\includegraphics[width=\columnwidth]{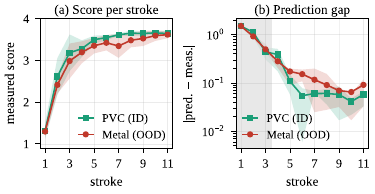}
\caption{Recovery on the in-distribution PVC mat and the held-out metal plate (five runs each, 11 strokes, model frozen). (a) Measured score per stroke (mean $\pm1$ SD). (b) Gap between predicted and measured score (mean, interquartile band, log scale); shading marks the first three strokes.}
\label{fig:recovery}
\end{figure}

Each run starts from a deliberately poor setting scoring about 1.3, modeling a controller tuned for one situation that is suddenly moved to another; the model stays frozen for 11 strokes, five runs per surface. On the in-distribution PVC mat and the held-out metal plate the score rises to a plateau within about six strokes (Figure~\ref{fig:recovery}a): $3.65\pm0.03$ (ID) and $3.58\pm0.10$ (OOD), converging in $5.6\pm1.0$ and $5.6\pm1.5$ strokes. Moving to the unseen surface costs only 0.07 in final quality.

\textbf{The online gradient is necessary (V1).} With the gradient disabled the score on metal stays at $1.37\pm0.05$, while the full method climbs from the same start to 3.58. On PVC, where the warm start already supplies good gains, freezing them still holds 3.37 and the update refines to 3.61 (Table~\ref{tab:ablation}); on metal, the update is the only route to recovery. From the same poor start on metal, BO-400 and Offline SAC (five runs each) recover but plateau below ours (3.40 and 3.43), with BO-400 varying most between runs.

\textbf{Re-conditioning closes the prediction gap.} Over the first three strokes the gap between predicted and measured score is about 1.0 on both surfaces, because the model has not seen the new contact state; over the last three strokes it is 0.05 (ID) and 0.08 (OOD) (Figure~\ref{fig:recovery}b). This is not a weight update: the model is frozen and re-conditioned through its inputs. The gap is measured post hoc on executed strokes and speaks to magnitude only; the direction of the update is tested separately below.

\subsection{Safety under Extreme Friction}
On the rubber mat wetted to $\mu\approx1.3$ we run our method, BO-400 and Offline SAC interleaved with rotated order, 8 runs of 5 strokes each, each from its own warm start. To record complete traces, the 50\,N cutoff is raised to a 100\,N backstop and we count the strokes that would have tripped it. TuRBO \citep{eriksson2019turbo} and SafeOpt \citep{sui2015safeopt} were run in a second session under the same protocol, interleaved with each other and initialized from our warm-start gains ($K_n{=}64$, $K_t{=}754$, $D_n{=}752$, $D_t{=}125$), a choice that can only help them. Both optimize their own Gaussian-process reward. Table~\ref{tab:friction} reports the results with the run as the statistical unit, and Table~\ref{tab:protocol} lists each method's protocol.

\begin{table}[tb]
\centering
\footnotesize
\setlength{\tabcolsep}{0.9pt}
\begin{tabular}{lcccccc}
\toprule
Method & score & $F_z^{\max}$ & $\Delta p^{\max}$ & $v^{\max}$ & $>$50\,N & $K_t/K_n$\\
 & & (N) & (mm) & (mm/s) & (\#) & \\
\midrule
Ours  & 3.47$\pm$.16 & 19.3$\pm$6.1 & 28$\pm$4 & 174$\pm$24 & 0 & 15.2$\pm$.8\\
BO-400 & 2.52$\pm$.41 & 49.0$\pm$17.4 & 92$\pm$49 & 318$\pm$142 & 4 & 2.9$\pm$.5\\
SAC & 2.58$\pm$.50 & 37.0$\pm$12.1 & 59$\pm$19 & 187$\pm$10 & 2 & 1.8$\pm$.1\\
\midrule
TuRBO$^\dagger$ & 3.39$\pm$.19 & 22.5$\pm$8.7 & 24$\pm$8 & 154$\pm$35 & 0 & 15.5$\pm$2.7\\
SafeOpt$^\dagger$ & 3.25$\pm$.22 & 26.0$\pm$10.2 & 32$\pm$11 & 152$\pm$26 & 0 & 3.6$\pm$.2\\
\bottomrule
\end{tabular}
\caption{Extreme out-of-distribution wiping ($\mu\approx1.3$), 8 runs $\times$ 5 strokes per method. Score and peak quantities are means over runs $\pm$ SD; $F_z^{\max}$ is each run's worst-stroke peak normal force; $>$50\,N counts strokes over all 40 that would have tripped the cutoff. $\Delta p^{\max}$: peak lateral (cross-path) deviation; $v^{\max}$: peak in-plane tool speed. Neither enters the gate, which uses the along-path deficit $\Delta x_t$, so a large lateral swing need not collapse the score. $^\dagger$Second session, initialized from our warm-start gains.}
\label{tab:friction}
\end{table}

\begin{table}[tb]
\centering
\small
\setlength{\tabcolsep}{3pt}
\begin{tabular}{lcccc}
\toprule
Method & start & offline & online update & session\\
\midrule
Ours & own & 400 & reward gradient + TR & 1\\
BO-400 & own & 400 & GP + EI & 1\\
Offline SAC & own & 400 & none (frozen policy) & 1\\
TuRBO & ours & 0 & GP + TR, Thompson & 2\\
SafeOpt & ours & 0 & GP + safe UCB & 2\\
\bottomrule
\end{tabular}
\caption{Protocol for the $\mu\approx1.3$ comparison. Start: each method's own warm start, or our warm-start gains. Offline: trials given before deployment. All methods run on the same surface with the tangential-force gate off and the same 50\,N watchdog (100\,N backstop while logging); each session is interleaved with rotated order. TR: trust region; EI: expected improvement.}
\label{tab:protocol}
\end{table}

Ours holds the peak normal force to $19.3\pm6.1$\,N and the score to $3.47\pm0.16$, while BO-400 and Offline SAC roughly double the peak force and deviate two to three times as far; the single worst stroke reached 32.6\,N for ours against 75.6\,N for BO-400, and BO-400 and SAC would have tripped the cutoff on 4 and 2 of their 40 strokes. With peak force as the pre-declared primary endpoint and a Holm correction over the four comparisons, ours differs from BO-400 and SAC (adjusted $p=0.013$ each; unpaired Mann--Whitney over runs, Cliff's $\delta$ 0.88--1.00), not from SafeOpt (0.12) and not from TuRBO (0.53).

\textbf{Two routes to safety.} TuRBO, which bounds its step with a trust region, stays safe (0/40) and matches our score (3.39 vs 3.47, $p=0.29$; peak force $p=0.53$, cross-session). SafeOpt does not bound its step but restricts evaluations to a safe set; it is also safe (0/40) but is driven to near-isotropic gains with lower quality (3.25, uncorrected $p=0.03$, exploratory). Since neither uses our surrogate, safety here comes from the search discipline---a bounded step or a constrained evaluation set---rather than from our reward's content. Where our method remains distinct is deployment cost and consistency: its update is one forward and backward pass through a frozen network, constant in the number of strokes seen (about 0.3\,ms on a single CPU thread), whereas a GP refit grows as $O(N^3)$; and its run-to-run $K_t/K_n$ spread is tighter than TuRBO's (SD 0.8 vs 2.7, Levene $p=0.012$, cross-session).

\begin{figure}[tb]
\centering
\includegraphics[width=\columnwidth]{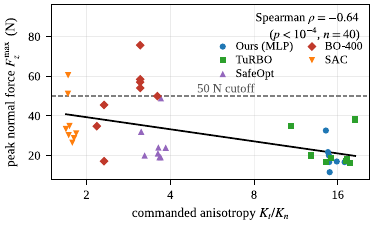}
\caption{Run-level peak normal force versus commanded anisotropy $K_t/K_n$, pooled over the five methods (40 runs; log $x$-axis; TuRBO and SafeOpt from the second session). Force falls with anisotropy; the dashed line marks the 50\,N cutoff.}
\label{fig:aniso}
\end{figure}

\textbf{Physical account: task-axis anisotropy.} Wiping needs opposite stiffness on its two axes: soft along the contact normal, so a height error does not become a large force, and stiff along the path, to resist friction without stick--slip. Our commanded ratio is $K_t/K_n=15.2\pm0.8$, against $2.9\pm0.5$ for BO-400 and $1.8\pm0.1$ for SAC ($p<0.001$, Cliff's $\delta=1.00$); the baselines stay near isotropic, so at least one axis is always mis-tuned. Pooled over all five methods at the run level, peak force falls (Spearman $\rho=-0.64$, $p<10^{-4}$) and score rises ($\rho=+0.77$) with $\log(K_t/K_n)$, and the trend already holds within the fully interleaved first session (Figure~\ref{fig:aniso}). SafeOpt is the informative exception: near-isotropic like BO-400 but with low force, which it obtains from its safe-set constraint at a cost in quality. Our gains make the normal axis strongly overdamped ($\zeta_n\approx15$ at $K_n\approx64$, $D_n\approx752$; $\omega_n\approx2.5$\,rad/s), so height disturbances are absorbed slowly instead of becoming force spikes, while the tangential axis sits near critical damping ($\zeta_t\approx1.0$--$1.6$), stiff enough to track the friction load with little lag. The steady contact force itself is held by the admittance loop tracking $\Fnd$: a static spring reading of 19.3\,N at $K_n\approx64$ would need about 300\,mm of compression, so the rendered $K_n$ shapes how quickly height disturbances reach the force rather than generating it. Earlier method-by-method runs show the same trend as a dose--response: at $K_t\approx140$ the lateral error was 106--161\,mm with speed spikes to about 560\,mm/s ($5.7\times$ the reference), against 23--30\,mm and $1.4$--$1.6\times$ at $K_t\approx660$--$750$. The warm start reaches the anisotropic region; the bounded step holds it, as TuRBO does from the same start, whereas EI's uncertainty term and a policy's extrapolation command large changes away from it once the surface changes.

\textbf{Initialization.} On hardware, BO-400 and SAC start from their own warm points, so initialization and update rule are confounded in that comparison. The separation rests on the step-size comparison under a common reward (same reward and initial gains), on TuRBO and SafeOpt (shared initial gains, divergent behavior), and on the closed-loop test below (shared initial gains, interleaved).

\subsection{Validating the Update Direction}
Because the deployed step is a partial derivative at a fixed observation, we test on hardware whether it improves the measured next-stroke reward, using a dynamics-chain (causal) gradient and a pure pre-action gradient as comparisons (Table~\ref{tab:direction}). The dynamics-chain variant composes a learned dynamics model $g(\oenv,z)\to\hat{o}_{\mathrm{dyn}}$, re-fitted on the same 400 trials, with the surrogate; the pre-action variant differentiates the model without using the measured outcome.

\begin{table}[tb]
\centering
\small
\setlength{\tabcolsep}{2.4pt}
\begin{tabular}{lccc}
\toprule
Test (metal plate) & Post-stroke & Chain & Pre-action\\
\midrule
Perturbation: reward rises & 4/4 & 2/4 & --\\
Perturbation: sign predicted & 4/4 & -- & --\\
Closed loop: final score & 3.51$\pm$0.09 & 3.31$\pm$0.32 & 2.59$\pm$0.31\\
\midrule
\multicolumn{4}{l}{Offline, 5 retrained seeds (held-out): pairwise cosine 0.94;}\\
\multicolumn{4}{l}{same half-space as the causal gradient $80\pm2$\%.}\\
\bottomrule
\end{tabular}
\caption{Tests of the update direction. Perturbation: paired $\pm$ gain steps along each gradient at 4 base gains, predictions recorded before execution. Closed loop: cold start, three update rules interleaved, 5 runs $\times$ 6 strokes each, same start, trust region and step rule (mean $\pm$ SD over runs).}
\label{tab:direction}
\end{table}

\textbf{Physical perturbations.} At four base gains on the held-out metal plate we executed paired strokes at $\pm$ small gain steps along each gradient, with predictions recorded before execution and one stroke per condition. Along the deployed gradient the measured reward rose at all four bases (mean $\Delta R=+0.69\pm0.41$, one-sided $p=0.02$; per-stroke noise SD 0.35 from ten pilot strokes), and the predicted sign was correct at all four; along the chain gradient it rose at two of four.

\textbf{Closed loop.} From a cold start (score $1.6\pm0.38$) on the same plate, the post-stroke update reaches a final-stroke score of $3.51\pm0.09$, consistent with the recovery experiment, the dynamics-chain update $3.31\pm0.32$ ($p=0.24$), and the pre-action update $2.59\pm0.31$ ($p=0.002$, Welch). The post-stroke update matches the causal chain with a 3.6-fold lower spread and clearly beats the pre-action form, which never sees the measured outcome and so cannot correct its model on an unseen surface. All three arms share the cold-start transient: the strokes with peak force above 50\,N occur in the first strokes (80\% in stroke 1), before any update.

\textbf{Seed stability.} Retraining the surrogate and the dynamics model with five seeds (5-fold, held-out gradients), the post-stroke direction is stable across seeds (mean pairwise cosine 0.94), shares the causal gradient's half-space at $80\pm2\%$ of points, and aligns positively with a local slope of the measured score (cosine 0.27--0.45 depending on the neighborhood). Offline, the causal gradient aligns better (0.51--0.63), but this advantage does not carry over to closed loop, where re-conditioning on the measured outcome matters more than the causal form.

\subsection{Reward Ablations on Hardware}
We ablate reward components on the PVC mat (Table~\ref{tab:ablation}; five runs per variant, V1 one session of 11 strokes at fixed gains): V1 disables the online gradient, V2 the stick--slip term, V3 the force term, V4 the position gate. Each ablation degrades the term it removes, and twice the optimizer exploits the omission: V3 collapses force tracking (0.37) yet still scores 3.02 on the other terms, and without the gate (V4) force tracking collapses to 0.02 as the arm adopts contorted postures that satisfy the ungated terms, confirming that the gate keeps the solution physical. V2 lowers $g_{ss}$ from 0.89 to 0.67 and also degrades oscillation and force variance, since stick--slip drives both.

\begin{table}[tb]
\centering
\small
\setlength{\tabcolsep}{3.5pt}
\begin{tabular}{lccccc}
\toprule
Variant & $g_f$ & $g_v$ & $g_\sigma$ & $g_{ss}$ & score\\
\midrule
Ours (full) & 0.95 & 0.92 & 0.96 & 0.89 & 3.61$\pm$0.05\\
V1 (no online gradient) & 0.57 & 0.91 & 0.94 & 0.96 & 3.37$\pm$0.06\\
V2 (no stick--slip term) & 0.98 & 0.85 & 0.85 & 0.67 & 3.35$\pm$0.12\\
V3 (no force term) & 0.37 & 0.94 & 0.96 & 0.82 & 3.02$\pm$0.14\\
V4 (no position gate) & 0.02 & 0.92 & 0.93 & 0.90 & 2.76$\pm$0.03\\
\bottomrule
\end{tabular}
\caption{Hardware ablations on the PVC mat: per-term scores and total score, each run's converged value is the mean of its final five strokes, and the total is reported as mean $\pm$ SD across runs. V1 keeps its gains fixed, so its SD is over repeated strokes at those gains.}
\label{tab:ablation}
\end{table}

\section{Discussion and Limitations}
Our evidence is empirical: the safety of the bounded update is an observed property of this system, not a guarantee. The online step is a partial derivative at a fixed post-stroke observation rather than the full causal gradient; the hardware tests above show that it is a usable ascent direction here, not that it is unbiased. The Lipschitz moderation applies to the surrogate, not to the physical contact map. Our surrogate-based update performs on par with TuRBO in quality and safety; its advantage is computational: a constant-time update of about 0.3\,ms against a Gaussian-process refit whose cost grows as $O(N^3)$, with tighter run-to-run gains as a secondary benefit. The high-friction runs are five strokes long and measure transient safety in the first adaptation steps, not the asymptotic behavior of Bayesian optimization.

\textbf{Scope.} We study one task, tool and robot, so we state when the method should transfer: (i) interaction quality can be captured by a differentiable, bounded surrogate reward fit from offline trials; (ii) adaptation acts on a low-dimensional continuous parameter space (we expect the analytic step to remain practical up to the 12 dimensions of a full 6-DoF impedance); (iii) one physical evaluation per step is available to re-condition the model; and (iv) contact is quasi-static within a step. Sanding and polishing share this structure; highly dynamic or impulsive contacts do not. Gains are held per stroke; for surfaces made of several materials, the same bounded update can be applied per stripe to give finer updates. Within-stroke contact-mode switches and smaller offline budgets are left to future work.

\textbf{Why refinement beats a one-shot policy here.} A one-shot policy must place a single gain setting that is good across the whole observation distribution, so with a bounded network and an indirect training signal it settles on a smooth approximation near, but not at, the per-context optimum. Iterative refinement starts from a warm point and takes small corrective steps, each conditioned on the latest measurement, so a sequence of bounded moves can settle on a sharper optimum than any single jump; the trust region that keeps the motion smooth also keeps the search from overshooting. This is an observation at the task and budgets we tested, not a claim about every policy architecture.

\section{Conclusion}
We presented an impedance adaptation framework that treats variable compliance as online optimization of a learned reward rather than policy learning. A compact surrogate, trained once on 400 trials and frozen, supplies analytic gradients that a trust-region step turns into small bounded updates. On hardware the controller recovers on an unseen low-friction surface in about six strokes and, on a high-friction surface far outside the training range, keeps the peak normal force about half that of Bayesian optimization and policy learning. Given the same physical reward, this safe behavior comes from the bounded update rule, which a trust-region Bayesian optimizer shares, together with a physically correct stiffness anisotropy that unbounded methods miss. Against that optimizer our surrogate reaches similar quality and safety at a much lower computational cost, a constant-time gradient step instead of a Gaussian-process refit that grows cubically with data; the post-stroke gradient is validated as an ascent direction on hardware rather than claimed as a causal gradient.

\bibliography{references}

\end{document}